\documentclass[letterpaper, 10 pt, conference]{ieeeconf}  

\IEEEoverridecommandlockouts                              

\usepackage{graphics} 
\usepackage{amsmath} 
\usepackage{amssymb}  
\usepackage{graphicx}
\usepackage{verbatim}
\usepackage{float}
\title{\LARGE \bf
Fully Spiking Model Predictive Control: Solving Constrained QPs with Primal-Dual Neural Dynamics
}

\author{
\thanks{This work has been submitted to the IEEE for possible publication. Copyright may be transferred without notice, after which this version may no longer be accessible.}
Graeme Damberger$^{1}$,
Chris Eliasmith$^{2}$
\thanks{$^{1}$ Centre for Theoretical Neuroscience, University of Waterloo; \texttt{graeme.damberger@uwaterloo.ca}}
\thanks{$^{2}$ Centre for Theoretical Neuroscience, University of Waterloo; \texttt{celiasmith@uwaterloo.ca}}
}

\newtheorem{assumption}{Assumption}

\newtheorem{proposition}{Proposition}

\begin{document}

\maketitle
\thispagestyle{empty}
\pagestyle{empty}

\begin{abstract}

Model predictive control (MPC) solves a constrained optimization online at every step, a computational cost that limits its implementation on embedded and low-power platforms.
Neuromorphic computing is a natural fit for this iterative and dynamic computation; however, existing neuromorphic MPC still offloads the optimization to a conventional processor.
We present a fully spiking MPC in which the constrained quadratic program is solved entirely by the network's own dynamics.
The control trajectory is parameterized in the shifted Legendre basis, compressing the optimization to a reduced set of coefficients.
The resulting problem is solved through primal--dual flow realized fully in spiking neurons through the Neural Engineering Framework.
We prove the ideal flow converges to the constrained optimum, and derive an ultimate bound relating the steady-state error to the neuron count.
On both a mass--spring--damper and 3-DOF hover system, we demonstrate closed-loop tracking, convergence of the control trajectory to the optimum, and that steady-state error falls at the inverse of neuron count.
\end{abstract}

\section{Introduction}

Model predictive control (MPC) has become a standard tool for constrained control.
At each step, MPC predicts the plant's behaviour over a prediction window and solves an optimization for the best control trajectory subject to a set of constraints; it then applies the first input and repeats \cite{mayne2000constrained}.
The defining strength of MPC is the ability to handle constraints on the state and input while performing optimally. 
However, the performance benefits that come with MPC also come at a cost: a constrained optimization for a linear plant with a quadratic program (QP) must be solved repeatedly and online in real time.
On embedded, fast, or power-limited platforms, this solve is the main bottleneck of MPC, motivating many works on efficient QP solvers \cite{stellato2020osqp} and moving the computation offline \cite{bemporad2002explicit}.

Neuromorphic hardware offers a different route in contrast to traditional computation. 
Spiking, event-driven, massively parallel architectures such as Loihi promise large gains in energy and latency neural for workloads \cite{davies2018loihi, davies2021advancing, schuman2022opportunities}, and their parallelism on low-power continuous-time dynamics aligns with the iterative and dynamical nature of optimization itself. 
This connection suggests that MPC can be solved within a spiking network rather than a conventional processor.

Two things are needed to solve MPC fully through neuromorphic architectures.
Solving optimizations with continuous-time dynamics is well established; neurodynamic optimization realizes linear and quadratic programs as the equilibrium of recurrent neural networks \cite{tank1986simple,kennedy1988neural,xia2000global}, and the Lagrangian and primal--dual flows underlying many such solvers \cite{arrow1958studies,zhang1992lagrange} carry a well-developed stability theory for convex problems \cite{feijer2010stability,cherukuri2016asymptotic, qu2019exponential}.
The closest relevant work is by \cite{shapero2014optimal}, which uses integrate-and-fire neurons to deploy the LASSO solver on Loihi \cite{davies2018loihi}; additionally, spiking networks are used to solve quadratic programs in \cite{mancoo2020understanding}.
However, neither embeds the QP in a control loop; both solve standalone problems rather than a receding-horizon MPC QP driven online by the plant state.
Separately, the Neural Engineering Framework (NEF) gives a principled mapping from vector computations and dynamical systems onto populations of spiking neurons \cite{eliasmith2003neural, bekolay2014nengo}, scaling from large cognitive models \cite{eliasmith2012spaun} to robotic control \cite{dewolf2016spiking,dewolf2023neuromorphic}.
A novel approach considers the combination of the above to solve a constrained MPC QP entirely in spiking dynamics, with the optimization performed by the neurons.

Recent neuromorphic MPC defines the gap clearly.
Halaly and Ezra Tsur implement MPC with spiking networks for autonomous driving; however, while an ensemble holds the control signals, the cost function and its optimization are resolved externally on a CPU \cite{halaly2023autonomous}.
Their follow-up adds real-time learning yet keeps the same separation between the CPU and spiking networks \cite{halaly2024continuous}.
In both of these works, the optimization runs off the neuromorphic platform and externally on a CPU.
Alternatively, for infinite-horizon optimal control, \cite{damberger2025LQR} solved for the feedback LQR control policy within neural population dynamics.
However, this work considered unconstrained and infinite-horizon optimal control, and its accuracy degraded with system order.

\smallskip
\noindent \textbf{Contributions.}
\begin{itemize}
    \item A shifted-Legendre projection of linear MPC that reduces the QP to a low-order coefficient problem.
    \item A fully spiking primal--dual solver for the resulting constrained QP, with conditioning that makes it representable in bounded neural populations.
    \item A stability analysis on the convergence of the ideal flow to the constrained optimum, and an ultimate bound relating steady state to neuron count.
    \item A closed-loop demonstration on a mass--spring--damper and 3-DOF hover system, validating convergence to the optimum, closed-loop tracking, and the predicted error--resource trade-off.
\end{itemize}

\section{Preliminaries}
\subsection{MPC}
Consider the discrete-time linear plant
\begin{equation}
    x_{k+1} = A x_k + Bu_k,
    \label{eq:plant}
\end{equation}
with state $x_k \in \mathbb R^n$, control $u\in \mathbb R^m$, dynamic matrix $A \in \mathbb R^{n\times n}$, input matrix $B\in \mathbb R^{n \times m}$, and discrete time index $k$.
Over a prediction horizon of $N_p$ steps, MPC finds a control sequence $\{u_k\}_{k=0}^{N_p-1}$ \cite{mayne2000constrained} that minimizes
\begin{equation}
    J = \sum_{k=1}^{N_p} \big(x_k - x_k^{\mathrm{ref}}\big)^{\!\top} Q \big(x_k - x_k^{\mathrm{ref}}\big) + \sum_{k=0}^{N_p-1} u_k^{\top} R\, u_k,
    \label{eq:cost_stage}
\end{equation}
with reference state $x_k ^{\mathrm{ref}} \in\mathbb R^n$, state weight $Q = Q^{\top} \succeq 0 \in \mathbb{R}^{n \times n}$, and control weight $R = R^{\top} \succ 0 \in \mathbb{R}^{m \times m}$.
The optimization \eqref{eq:cost_stage} is solved subject to $u_k \in \mathcal{U}$ and $x_k\in\mathcal{X}$, where $\mathcal{U} \subseteq \mathbb R^m$ and $\mathcal X \subseteq \mathbb R^n$ are the admissible input and state sets.

Iterating \eqref{eq:plant} from an initial state $x_0 \in \mathbb R^n$ gives for each $k$

\begin{equation}
    x_k = A^{k} x_0 + \sum_{j=0}^{k-1} A^{\,k-1-j} B\, u_j.
    \label{eq:rollout}
\end{equation}
Stacking the predicted states and controls over the horizon,
\begin{equation}
    X = \begin{bmatrix} x_1 \\ x_2 \\ \vdots \\ x_{N_p} \end{bmatrix} \in \mathbb{R}^{N_p n}, \qquad
    U = \begin{bmatrix} u_0 \\ u_1 \\ \vdots \\ u_{N_p-1} \end{bmatrix} \in \mathbb{R}^{N_p m},
    \label{eq:stack_XU}
\end{equation}
equation \eqref{eq:rollout} is written compactly as
\begin{equation}
    X = \mathcal{A}\, x_0 + \mathcal{B}\, U,
    \label{eq:condensed}
\end{equation}
with stacked prediction matrices
\begin{equation}   
    \mathcal{A} = \begin{bmatrix} A \\ A^{2} \\ \vdots \\ A^{N_p} \end{bmatrix} \in \mathbb{R}^{N_p n \times n}, \nonumber
\end{equation}   

\begin{equation}
    \mathcal{B} = \begin{bmatrix}
        B & 0 & \cdots & 0 \\
        AB & B & \cdots & 0 \\
        \vdots & \vdots & \ddots & \vdots \\
        A^{N_p-1}B & A^{N_p-2}B & \cdots & B
    \end{bmatrix} \in \mathbb{R}^{N_p n \times N_p m}. \nonumber
\end{equation}
Collecting the stacked reference $X_{\mathrm{ref}} = [\,(x_1^{\mathrm{ref}})^{\top}, \dots, (x_{N_p}^{\mathrm{ref}})^{\top}\,]^{\top} \in \mathbb{R}^{N_p n}$ and the block-diagonal weights
\begin{eqnarray}    
    \bar{Q} &=& I_{N_p} \otimes Q \in \mathbb{R}^{N_p n \times N_p n}, \nonumber \\
    \bar{R} &=& I_{N_p} \otimes R \in \mathbb{R}^{N_p m \times N_p m},
    \label{eq:blockweights}
\end{eqnarray}
with $N_p \times N_p$ identity matrix $I_{N_p}$ and Kronecker product $\otimes$, the cost \eqref{eq:cost_stage} becomes
\begin{equation}
    J = \big(X_{\mathrm{ref}} - X\big)^{\!\top} \bar{Q}\, \big(X_{\mathrm{ref}} - X\big) + U^{\top} \bar{R}\, U. \nonumber
\end{equation}
Substituting \eqref{eq:condensed} and defining the constant offset $d = X_{\mathrm{ref}} - \mathcal{A} x_0 \in \mathbb{R}^{N_p n}$ gives $X_{\mathrm{ref}} - X = d - \mathcal{B} U$, hence
\begin{align}
    J &= \big(d - \mathcal{B} U\big)^{\!\top} \bar{Q} \big(d - \mathcal{B} U\big) + U^{\top} \bar{R}\, U \nonumber \\
      &= U^{\top}\!\big(\mathcal{B}^{\top} \bar{Q}\, \mathcal{B} + \bar{R}\big) U - 2\, U^{\top} \mathcal{B}^{\top} \bar{Q}\, d + d^{\top} \bar{Q}\, d. \nonumber
\end{align}
Dropping the $U$-independent term $d^{\top}\bar{Q} d$ and collecting
\begin{eqnarray}
    H_U &=& 2\big(\mathcal{B}^{\top} \bar{Q}\, \mathcal{B} + \bar{R}\big) \in \mathbb{R}^{N_p m \times N_p m}, \nonumber \\
    f_U &=& -2\, \mathcal{B}^{\top} \bar{Q}\, d \in \mathbb{R}^{N_p m},
    \label{eq:Hf_U}
\end{eqnarray}
the problem reduces to the quadratic program (QP)
\begin{equation}
    \min_{U}\; \tfrac{1}{2}\, U^{\top} H_U\, U + f_U^{\top} U
    \quad \text{s.t.} \quad G U \leq h,
    \label{eq:qp_U}
\end{equation}
where the constraints stack into $G U\leq h$ with $G \in\mathbb{R}^{c\times N_pm}$, $h \in\mathbb R^c$, and $c$ the total number of inequalities.
The Hessian $H_U$ is constant, and only $f_U$ depends on online data $(x_0, X_{\mathrm{ref}})$, and solely through the offset $d$.
Traditional receding-horizon MPC solves \eqref{eq:qp_U} at each step, applies only the initial control signal $u_0$, and repeats \cite{mayne2000constrained,bemporad2002explicit}.

\subsection{Legendre Polynomials}
The Legendre polynomials are orthogonal on $[-1,1]$; for this work, we shift the polynomials $P_j(\theta) $\cite{voelker2018improving, voelker2019lmu} over the domain of $[0,1]$ with order $N$ and normalized time value $\theta$.
The shifted Legendre polynomials satisfy the orthogonality constraint of 
\begin{equation}
    \int_0^1 P_i(\theta)\, P_j(\theta)\, d\theta = \frac{1}{2i+1}\,\delta_{ij},
    \label{eq:ortho}
\end{equation}
with Kronecker delta $\delta_{ij}$ equal to $1$ if $i=j$ and $0$ otherwise.

A scalar trajectory $u(\theta)$, $\theta\in[0,1]$, is approximated by an expansion of the first $N$ shifted Legendre polynomials,
\begin{equation}
    u(\theta) \approx \sum_{j=0}^{N-1} P_j(\theta)\, m_j = P(\theta)\, M, \nonumber
\end{equation}
with basis row vector $P(\theta) = [\,P_0(\theta), \dots, P_{N-1}(\theta)\,] \in \mathbb{R}^{1 \times N}$ and coefficient vector $M = [\,m_0, \dots, m_{N-1}\,]^{\top} \in \mathbb{R}^{N}$.
Orthogonality \eqref{eq:ortho} gives a well-conditioned basis and lets smooth trajectories 
be captured with $N\ll N_p$, reducing the number of decision variables relative to the original sequence $U$ \cite{damberger2025legendreMPC}.

\subsection{NEF}
The Neural Engineering Framework (NEF) \cite{eliasmith2003neural,bekolay2014nengo} computes vector and scalar operations represented within populations of spiking neurons through three principles.

\textbf{Representation.} A population of $N_\mathrm{neur}$ neurons represents a vector $x\in\mathbb{R}^d$. 
A given neuron $i$ encodes the state variable $x$ as an activity 
\begin{equation}
    a_i(x) = G_i\!\left[\,\alpha_i\, e_i^{\top} x + j_i\,\right], \nonumber
\end{equation}
with a neuron model $G_i[\cdot]$, gain $\alpha_i>0$, encoder $e_i\in\mathbb R^d$ with magnitude $1$ ($\|e_i\|=1$), and bias current $j_i$.
For this work, we assume the neuron model takes the form of a leaky integrate-and-fire neuron.
The representation principle recovers the original value through a linear decoding
\begin{equation}
    \hat{x} = \sum_{i=1}^{N_{\mathrm{neur}}} a_i(x)\, d_i, \nonumber
\end{equation}
with decoding weights $d_i \in \mathbb{R}^{d}$ obtained by least squares,
\begin{equation}
    \{d_i\} = \arg\min_{\{d_i\}} \int \Big\| x - \sum_{i} a_i(x)\, d_i \Big\|^{2} dx.
    \label{eq:decoders}
\end{equation}

\textbf{Transformation.} The second principle, transformation, approximates a function $f:\mathbb{R}^d\to\mathbb{R}^p$ from the same activities as representation using function specific decoders $d_i^f$ obtained from the same least squares as \eqref{eq:decoders} with $f(x)$ in place of $x$,
\begin{equation}
    \hat{f}(x) = \sum_{i=1}^{N_{\mathrm{neur}}} a_i(x)\, d_i^{f},
    \label{eq:transform}
\end{equation}

\textbf{Dynamics.} The final principle, dynamics, assumes that a neural synapse is modelled as a low-pass filter $h(t) = \frac{1}{\tau}e^{-t/\tau}$ with time constant $\tau$.
For a represented state variable $x$ with desired dynamics 
\begin{equation}
    \dot{x} = f(x) + g(u),
    \label{eq:nef_dyn}
\end{equation}
with input $u$, dynamics $f(\cdot)$, and input map $g(\cdot)$ can be realized through a recurrently connected population.
To realize the dynamic system, the input and recurrent transformations of the population are solved to approximate
\begin{equation}
     f'(x) = \tau f(x) + x, \qquad g'(u) = \tau g(u).
    \label{eq:nef_map}
\end{equation}
Under the augmented dynamics of \eqref{eq:nef_map} and synaptic filtering $h(t)$, the filtered state is $x = h * \big(f'(x) + g'(u)\big)$, which in the Laplace domain is $(1 + \tau s)\, X = F' + G'$, hence $s X = \tfrac{1}{\tau}\big(f' + g' - x\big)$, and matching to \eqref{eq:nef_dyn} gives \eqref{eq:nef_map}.
\section{Methodology}
\subsection{Linear Legendre MPC}
We begin by rewriting the control sequence \eqref{eq:stack_XU} in the shifted Legendre basis \cite{damberger2025legendreMPC}.
We evaluate the first $N$ shifted Legendre Polynomials at the horizon sample times $\theta_k = k/(N_p-1)$,$k = 0, \dots, N_p-1$.
We then stack the rows $P(\theta_k)\in\mathbb R^{1\times N}$ into 
\begin{equation}
    P = \begin{bmatrix} P(\theta_0) \\ \vdots \\ P(\theta_{N_p-1}) \end{bmatrix} \in \mathbb{R}^{N_p \times N}. \nonumber
\end{equation}
For $m$ inputs, we form the block basis $\mathcal{P} = P \otimes I_m \in \mathbb R^{N_pm\times Nm}$, with $m\times m$ identity $I_m$, and write the control sequence as
\begin{equation}
    U = \mathcal{P} M, \qquad M \in \mathbb{R}^{N m},
    \label{eq:U_PM}
\end{equation}
such that the Legendre coefficients $M$ become the decision variable.
Since $N < N_p$, the vector $M$ carries far fewer entries than $U$, and as such, the controller optimizes a smooth low-order trajectory rather than one independent sample per horizon step.

We substitute \eqref{eq:U_PM} into the condensed QP \eqref{eq:qp_U}.
With $J = \tfrac{1}{2} U^{\top} H_U U + f_U^{\top} U$ and $U = \mathcal{P} M$, the cost collapses to $\tfrac{1}{2} M^{\top}(\mathcal{P}^{\top} H_U \mathcal{P}) M + (\mathcal{P}^{\top} f_U)^{\top} M$, giving the reduced QP
\begin{equation}
    \min_{M}\; \tfrac{1}{2} M^{\top} H M + f^{\top} M \quad \text{s.t.} \quad C M \leq b,
    \label{eq:qp_M}
\end{equation}
with
\begin{align}
    H &= \mathcal{P}^{\top} H_U\, \mathcal{P} = 2\big(\Psi^{\top} \bar{Q}\, \Psi + \mathcal{P}^{\top} \bar{R}\, \mathcal{P}\big) \in \mathbb{R}^{N m \times N m}, \nonumber
    \\
    f &= \mathcal{P}^{\top} f_U = -2\, \Psi^{\top} \bar{Q}\, d \in \mathbb{R}^{N m}. \nonumber
\end{align}
Here $\Psi = \mathcal B\,\mathcal P \in\mathbb R^{N_p n \times Nm}$ is the condensed Legendre input map, $H_U, f_U$ are the control sequence QP terms \eqref{eq:Hf_U}, $\bar Q,\bar R$ are the block weights \eqref{eq:blockweights}, and $d = X_{\mathrm{ref}}-\mathcal Ax_0$ the constant offset \eqref{eq:condensed}.
The Hessian $H$ is constant, so we factor it once offline.
The linear term $f$ is the only quantity that we recompute online, and it is affine in the plant state $x_0$ and reference $X_{\mathrm{ref}}$, 
\begin{equation}
    f = K_f\, X_{\mathrm{ref}} - K_f\, \mathcal{A}\, x_0, \qquad K_f = -2\, \Psi^{\top} \bar{Q} \in \mathbb{R}^{N m \times N_p n}.
    \label{eq:f_affine}
\end{equation}
We precompute $K_f$ and $K_f\mathcal A$ offline; therefore, each online update of $f$ reduces to two matrix--vector products against the current reference and state.

\textbf{Constraint Reduction.} We reduce the constraints through the same substitution as the cost.
Since $U = \mathcal{P} M$, the stacked constraints $G U \leq h$ from \eqref{eq:qp_U} becomes 
\begin{equation}
    C M \leq b, \qquad C = G \mathcal{P} \in \mathbb{R}^{c \times N m}, \quad b = h, \nonumber
\end{equation}
such that the constraints that exist from the original inequalities are transferred from the control sequence to the Legendre coefficients.

\subsection{Primal Dual Dynamics}

We solve \eqref{eq:qp_M} through the saddle-point flow of its Lagrangian \cite{arrow1958studies,feijer2010stability}
\begin{equation}
    \mathcal{L}(M, \lambda) = \tfrac{1}{2} M^{\top} H M + f^{\top} M + \lambda^{\top}(C M - b), \nonumber
\end{equation}
with multipliers $\lambda \in \mathbb R^c$, $\lambda \geq 0$.
Differentiating $\mathcal{L}$ yields the primal-dual gradient flow, which we scale by primal and dual rates $k_p, k_d>0$:
\begin{equation}
    \dot{M} = k_p\big(-H M - f - C^{\top} \lambda\big), \qquad
    \dot{\lambda}_i = k_d\, \big[\, C_i M - b_i \,\big]_+^{\lambda_i},
    \label{eq:pd_gains}
\end{equation}
for $i = 1,\dots,c$, with $C_i \in \mathbb{R}^{1 \times Nm}$ the $i$-th row of $C$, $b_i \in \mathbb{R}$ its bound, and $\lambda_i \in \mathbb{R}$ the corresponding multiplier.
The operator $[\cdot]_+^{\lambda_i}$ projects the vector field onto the nonnegative component at $\lambda_i$ \cite{feijer2010stability},
\begin{equation}
    \big[v_i\big]_+^{\lambda_i} =
    \begin{cases}
    v_i, & \lambda_i>0 \ \text{or} \ v_i > 0, \\
    0, & \lambda_i = 0 \ \text{and} \ v_i \le 0,
    \end{cases}
    \label{eq:proj}
\end{equation}
where $v = CM-b \in \mathbb{R}^c$ is the constraint residual.
A violated constraint ($CM>b$) drives its multiplier upward, which, as a result, tightens the penalty $-C^\top \lambda$ on $\dot M$ until the constraints are satisfied $CM = b$, while a slack constraint relaxes its multiplier back to zero, which is held by the projection.

At the equilibrium $(M^\star, \lambda^\star)$, the flow \eqref{eq:pd_gains} reproduces the Karush--Kuhn--Tucker (KKT) conditions \cite{boyd2004convex}, the first-order necessary and, for convex QP, sufficient conditions for optimality of \eqref{eq:qp_M},
\begin{alignat}{2}
    H M^{\star} + f + C^{\top} \lambda^{\star} &= 0 &\quad& \text{(stationarity)}, \nonumber \\
    C M^{\star} - b &\leq 0 && \text{(primal feasibility)}, \nonumber \\
    \lambda^{\star} &\geq 0 && \text{(dual feasibility)}, \nonumber \\
    \lambda^{\star}_i\, (C M^{\star} - b)_i &= 0 \;\; \forall i &\quad& \text{(complementary slackness)}. \label{eq:kkt}
\end{alignat}
We prove convergence to the optimum in Section~\ref{sec:stability}.

\subsection{Neural realization}
\label{subsec:neural_realization}
We map the flow \eqref{eq:pd_gains} onto two spiking populations using the NEF \cite{eliasmith2003neural, bekolay2014nengo} through Principle~3 \eqref{eq:nef_map}.
We let one population represent the primal variable $M$, and the other represent the multipliers $\lambda$.
The primary challenge of this proposed setup is representational: since an NEF ensemble represents a vector only over a bounded region, differences in the relative ranges of the represented vector produce uneven representational accuracy across dimensions.
Since $M$ is not unit-scaled, we first normalize the primal problem so that its represented values have unit radius for optimal representational accuracy.

\textbf{Preconditioning.} The Hessian $H$ has two undesirable properties for neural dynamics: first, its condition number $\kappa$ sets how slowly the worst-conditioned direction of the primal flow converges \cite{nocedal2006numerical}, and second, its spectrum sets the scale of $M$, neither of which is known ahead of time.
We propose whitening \cite{boyd2004convex} to remove both at once.
We take the symmetric root $D = H^{-1/2}$ from the eigendecomposition $H = V\Lambda V^\top$, such that $D = V\Lambda^{-1/2}V^\top$, and preconditioning the primal gradient by $D$, the quadratic flow becomes
\begin{equation}
    D H D = H^{-1/2} H H^{-1/2} = I,
    \label{eq:whiten_identity}
\end{equation}
where every mode now converges at the same rate $k_p$ and $\kappa(H)$ disappears.
We then address the scale of the represented vector $M$.
We simply measure the range of each whitened coordinate directly under the constraint set
\begin{equation}
        S_i = \max\big\{\, |y_i| : C D y \leq b \,\big\}, \qquad i = 1, \dots, N m,
    \label{eq:feasible_extent}
\end{equation}
for the largest feasible value $S_i$ in each direction, and normalize by that value.
We combine the two steps \eqref{eq:whiten_identity} and \eqref{eq:feasible_extent} into the decode map
\begin{equation}
    M = D \operatorname{diag}(S)w, \qquad w \in [-1, 1]^{N m},
    \label{eq:whiten_scale}
\end{equation}
which confines the represented variable $w$ to the unit radius.

We realize the flow of $w$ by the conditioned primal gradient with $\Xi = \operatorname{diag}(S)^{-1}D$,
\begin{eqnarray}    
\dot w &=& -k_p\,\Xi\!\left(H D\operatorname{diag}(S)\,w + f + C^\top\lambda\right),
\quad \nonumber
\\
\dot\lambda_i &=& k_d\!\left[\tilde C_i w - \tilde b_i\right]_+^{\lambda_i},
\label{eq:precond_flow}
\end{eqnarray}
where the constraints become $\tilde{C} = C D\, \operatorname{diag}(S) \in \mathbb R^{c\times Nm}$.
This forces the new decision variable $w$ to exist within the unit radius.
We then carry this change of variable \eqref{eq:whiten_scale} through the flow dynamics, the primal Hessian holds at $\tilde{H} = I$, and the input map $K_f$ rescales to
\begin{equation}
    \tilde{K}_f = \operatorname{diag}(S)^{-1} D\, K_f, \nonumber
\end{equation}
while the constraints become $\tilde{C} = C D\, \operatorname{diag}(S)$.
With this approach, it is also worth noting that we rescale each constraint row to a unit norm $\tilde{C}_j \leftarrow \tilde{C}_j / \rho_j$ and $\tilde{b}_j \leftarrow b_j / \rho_j$ with $\rho_j = \lVert (C D)_j \rVert_2$, such that no single constraint dominates the multiplier dynamics and they can all share a single ensemble radius.

\textbf{Primal population.} The population which represents the decision variable $w$ has to reproduce the dynamics \eqref{eq:precond_flow}, which we do through Principle~3 of the NEF \eqref{eq:nef_map}.
Principle~3 divides the dynamics into a recurrent and input connection.
We let the terms of the dynamics which rely on $w$ itself be the recurrent connection as $\tau(-k_p \tilde{H}) + I$, which with $\tilde{H} = I$ is just $(1 - \tau k_p) I$.
Every other term in the dynamics is the input connection.
For the input, we write the linear term out with \eqref{eq:f_affine} giving $-\tilde{f} = -\tilde{K}_f X_{\mathrm{ref}} + \tilde{K}_f \mathcal{A} x_0$, such that the reference enters through $-\tau k_p \tilde{K}_f$ and the current plant state through $+\tau k_p \tilde{K}_f \mathcal{A}$, while the multipliers close the loop through $-\tau k_p \operatorname{diag}(S)^{-1} D C^{\top}$.  
Since $\tilde{f}$ is affine in $x_0$ and $X_\mathrm{ref}$, these are all static weight connections and the network never has to rebuild; instead, it just responds to whatever the two input signals are.

\textbf{Dual Population.} The dual population represents the Lagrangian multipliers with dynamics through a feedback connection.
However, the dual update must keep $\lambda \geq 0$; rather than decode the rectification $[\cdot]_+$ as a function through the neurons' nonlinearity, we enforce it exactly in the representation.
We fix the encoders to $+1$ and sample intercepts from the range $[0,1]$, such that the ensemble can only represent positive values $\lambda\geq0$ and reproduces $[\cdot]_+$ by construction.
The dynamics $\dot{\lambda} = k_d(\tilde{C} w - \tilde{b})$ then become those of a simple integrator with no term relying on $\lambda$ itself; as such, Principle~3 leaves the recurrent connection as just the identity.
The primal population drives the dynamics through the input $\tau k_d \tilde{C}$ and constant bias $-\tau k_d\tilde b$.

\textbf{Control output.} At each instant, the control which we actually apply is the first sample of the planned control trajectory decoded from the decision variable $w$,
\begin{equation}
    u_0 = \big(P(\theta_0) \otimes I_m\big) M = \big(P(\theta_0) \otimes I_m\big) D\, \operatorname{diag}(S)\, w, \nonumber
\end{equation}
and sent directly to the plant.
We let the two populations, primal and dual, interact continuously, and as $x_0$ and $X_\mathrm{ref}$ move, \eqref{eq:f_affine} shifts the input to the primal population such that the saddle flow chases a moving optimum.
The solving and control run together such that the network delivers an anytime receding-horizon control law, updating its solution in a warm-starting fashion rather than restarting the QP at every step.
We note that $f$ in \eqref{eq:f_affine} is affine, so both the decoding and the bias are affine in the plant space and, as such, static connection weights.

\section{Stability}
\label{sec:stability}
We analyze stability in two stages.
First, we prove the ideal continuous-time flow \eqref{eq:pd_gains} converges to the constrained optimum, and note that the preconditioning introduced in Section~\ref{subsec:neural_realization} preserves this convergence while making its rate uniform.
We then account for the spiking approximation, showing that the decoded states reach a neighbourhood around the optimum whose radius shrinks with the neuron count.
Throughout this section we let $\mathcal{I} = \{\, i:C_i M^\star = b_i \,\}$ denote the active set of constraints at the optimum and $C_\mathcal{I} \in \mathbb{R}^{|\mathcal{I}| \times Nm}$ are the corresponding rows of $C$.
The following analysis relies on two conditions at $(M^\star,\lambda^\star)$ that are standard in constrained optimization \cite{nocedal2006numerical}.
\begin{assumption}[LICQ]\label{as:licq}
The active constraint gradients at $M^\star$ are linearly independent such that $C_\mathcal{I}$ has full row rank.
\end{assumption}
\begin{assumption}[Strict complementarity]\label{as:strictComp}
    Each active constraint has $\lambda_i^\star > 0$ for all $i \in \mathcal{I}$, and each inactive constraint has $\lambda_i^\star=0$ for $i\notin\mathcal{I}$.
\end{assumption}

\subsection{Convergence of the Ideal Flow}
\begin{proposition}
\label{prop:ideal}
Let $H\succ 0$, let the QP \eqref{eq:qp_M} be feasible, and let Assumption~\ref{as:licq} hold. Then from any initialization $(M(0), \lambda(0))$ with $\lambda(0)\ge 0$, the flow \eqref{eq:pd_gains} converges asymptotically to the unique KKT point $(M^\star, \lambda^\star)$ of \eqref{eq:qp_M}.
\end{proposition}

Because $H\succ0$, the QP is strictly convex, so its optimum $M^\star$ is unique; feasibility then guarantees a multiplier $\lambda^\star\geq0$ such that $(M^\star,\lambda^\star)$ satisfies the KKT conditions \eqref{eq:kkt} \cite{feijer2010stability, cherukuri2016asymptotic}.
We propose a Lyapunov candidate function which takes the squared distance to the optimum,
\begin{equation}
    V(M, \lambda) = \frac{1}{2 k_p}\lVert M - M^\star\rVert^2 + \frac{1}{2 k_d}\lVert \lambda - \lambda^\star\rVert^2 \;\geq\; 0,
    \label{eq:lyap}
\end{equation}
such that when $V(M, \lambda)=0$ at $(M^\star, \lambda^\star)$.
We then take the derivative of \eqref{eq:lyap} along \eqref{eq:pd_gains} for 
\begin{equation}
    \dot V = -(M - M^\star)^\top\!\big(H M + f + C^\top \lambda\big) + (\lambda - \lambda^\star)^\top \big[\, C M - b \,\big]_+^\lambda .
    \label{eq:vdot_raw}
\end{equation}
The updates of the dual variable in \eqref{eq:vdot_raw} include a projection $[v]_+^\lambda$ of the residual $v = CM - b$ from \eqref{eq:proj}, which prevents each multiplier from going negative.
We first replace this projection with the plain residual using the upper bound
\begin{equation}
    (\lambda - \lambda^\star)^\top [v]_+^\lambda \;\leq\; (\lambda - \lambda^\star)^\top v \qquad \text{for any } \lambda^\star \geq 0.
    \label{eq:proj_ineq}
\end{equation}
By \eqref{eq:proj} the only coordinate at which $[V_i]_+^{\lambda_i} \neq v_i$ is one with $\lambda_i = 0$ and $v_i \le 0$, where $[v_i]_+^{\lambda_i} = 0$.
Therefore, at this value, the difference between the projected and original term is
\begin{equation}
    (\lambda_i - \lambda^\star_i)\,\left(0 - v_i\right) = (0-\lambda_i^\star)(-v_i) =  \lambda^\star_i\, v_i \;\leq\; 0, \nonumber
\end{equation}
where $\lambda_i=0$, $\lambda^\star_i \geq 0$, and $v_i \le 0$.
At each other value, there is no difference and the original matches the projected term.
Therefore, each constraint ensures that the original residual is always larger, validating \eqref{eq:proj_ineq}.
We then apply \eqref{eq:proj_ineq} to \eqref{eq:vdot_raw},
\begin{equation}
    \dot V \leq -(M - M^\star)^\top\!\big(H M + f + C^\top \lambda\big) + (\lambda - \lambda^\star)^\top (C M - b).
    \label{eq:vdot_proj}
\end{equation}
The Stationary KKT condition gives $H M^\star + f = -C^\top \lambda^\star$, so $H M + f + C^\top \lambda = H(M - M^\star) + C^\top(\lambda - \lambda^\star)$, and the two cross terms of \eqref{eq:vdot_proj} cancel out for
\begin{equation}
    \dot V \leq -(M - M^\star)^\top H (M - M^\star) + \lambda^\top(C M^\star - b), \nonumber
\end{equation}
where, since $\lambda^{\star\top}(C M^\star - b) = 0$, as no constraints are violated at the optimum, we used $(\lambda - \lambda^\star)^\top(C M^\star - b) = \lambda^\top(C M^\star - b)$.
The remaining last term is strictly non-positive: $C M^\star - b \leq 0$ by primal feasibility and $\lambda \geq 0$.
We bound the Hessian term by its own smallest eigenvalue for 
\begin{eqnarray}
    \dot V &\leq& -(M - M^\star)^\top H (M - M^\star) + \lambda^\top(C M^\star - b) \nonumber \\ &\leq& -\mu(H)\,\lVert M - M^\star\rVert^2 +\lambda^\top(C M^\star - b) \nonumber \\ &\leq& 0, \nonumber
\end{eqnarray}
with $\mu(H)>0$ the smallest eigenvalue of $H$.
Since $V$ is quadratic and unbounded, $\dot V \le 0$ ensures that the trajectories of the flow \eqref{eq:pd_gains} are bounded.
The constraints make the flow \eqref{eq:pd_gains} discontinuous, so by \cite{cherukuri2016asymptotic}, the trajectories converge to the largest invariant set in $\{\dot V = 0\}$.
In this set $M = M^\star$, and as such $\dot M = 0$, which by \eqref{eq:pd_gains} also gives $C^\top(\lambda - \lambda^\star) = 0$.
Therefore, since complementarity ensures $\lambda$ and $\lambda^\star$ are on $\mathcal I$, Assumption~\ref{as:licq} gives $\lambda = \lambda^\star$ and the invariant set is just a single point at $(M^\star, \lambda^\star)$.

\textbf{Preconditioning.} In section \ref{subsec:neural_realization} we introduced a preconditioning such that the network integrates $w$ rather than $M$ in \eqref{eq:pd_gains}, with $M = D\operatorname{diag}(S) w$ from \eqref{eq:whiten_scale} and primal drift $\dot w = -k_p\, \Xi\big(H M + f + C^\top \lambda\big)$, where $\Xi = \operatorname{diag}(S)^{-1} D$ is the whitening and scaling preconditioning term of the neural realization.
Since $\Xi$ is invertible, $\Xi(H M + f + C^\top \lambda) = 0$ if and only if $H M + f + C^\top \lambda = 0$, which is exactly the equilibrium under the KKT conditions and is unmoved by the preconditioner.

Convergence also carries over under the change of variable. 
We update the Lyapunov function under this change of variable to give
\begin{equation}
    V_w = \frac{1}{2 k_p}(w - w^\star)^\top \operatorname{diag}(S)^2 (w - w^\star) + \frac{1}{2 k_d}\lVert \lambda - \lambda^\star\rVert^2, 
    \nonumber
\end{equation}
where $w^\star = \big(D\operatorname{diag}(S)\big)^{-1} M^\star$.
The weight $\operatorname{diag}(S)^2$ is exactly what cancels out the primal--dual terms, since $\operatorname{diag}(S)^2\, \Xi C^\top = \big(C D\operatorname{diag}(S)\big)^\top$ and reduces to $\dot V_w \leq -\lVert \operatorname{diag}(S)(w - w^\star)\rVert^2 \leq 0$.
Because $\tilde H = \Xi H D\operatorname{diag}(S) = I$ from \eqref{eq:whiten_identity}, every primal direction contracts at a common rate set by $k_p$ and independent of $\kappa$.
Therefore, the preconditioning step gives a uniform convergence rate.

\subsection{Convergence under Neural Approximation}
Since we are using spiking neural networks to approximate the dynamics through the NEF Principle~3, we introduce a representational error.
The spiking recurrent network realizes the preconditioned flow only up to the error of the NEF representation and decoding.
Since Principle~3 reproduces the target dynamics in the mean over time, the relevant residual error is representational rather than temporal, and as such the decoded transform carries a bounded error term.
We collect the primal and dual states into $z = (w, \lambda)$ and let the ideal flow \eqref{eq:precond_flow} be $F(z)$ such that the network integrates
\begin{equation}
    \dot z = F(z) + \varepsilon(z), \qquad \lVert\varepsilon(z)\rVert \leq \Delta(N_\mathrm{neur}),
    \label{eq:perturbed}
\end{equation}
with decode error $\varepsilon(z)$ bounded by $\Delta$ for a given neuron count $N_\mathrm{neur}$, where $\Delta$ decreases with neuron count towards zero as $N_\mathrm{neur} \to \infty$ \cite{eliasmith2003neural}.
Under Assumptions~\ref{as:licq} and \ref{as:strictComp}, the active set of constraints is locally constant, so near $z^\star$ the flow is linear.
Since $\Xi$ and $D\operatorname{diag}(S)$ are fixed and invertible, the linearization is similar to the original primal--dual form; $z^\star$ is exponentially stable. 
Since an exponentially stable equilibrium tolerates a bounded additive perturbation with an offset proportional to the size of the perturbation \cite[Ch.~9]{khalil2002nonlinear}, \eqref{eq:perturbed} enters and remains within
\begin{equation}
    \lVert z(t) - z^\star\rVert \;\leq\; \gamma\, \Delta(N_\mathrm{neur}),
    \label{eq:ultimate_bound}
\end{equation}
for a constant $\gamma>0$ from the linearization.
Therefore, the decoded solution settles to a radius set by the representational error, which shrinks with more neurons, rather than the exact optimum. 
In Section~\ref{sec:results}, we verify this $N_\mathrm{neur}$-dependence.

We note that the bound \eqref{eq:ultimate_bound} relies on Assumption~\ref{as:strictComp} and degrades as it weakens.
The active set argument holds only in a neighbourhood of $z^\star$ whose size is set by the smallest active multiplier $\lambda^\star_\mathrm{min}$.
Therefore, the result requires $\gamma\Delta(N_\mathrm{neur})$ to be small relative to $\lambda^\star_\mathrm{min}$, since a marginally active constraint may have its multiplier pushed across zero by the representational error, changing the active set.
This is a limitation of the controller under finite neurons rather than a result from the proof.

\subsection{Closed Loop Stability}
The stability analysis conducted so far considers only open-loop convergence of the QP.
Propositions~\ref{prop:ideal} and \eqref{eq:ultimate_bound} evaluate the convergence to the optimum of a fixed QP, with the state $x_0$ and reference held constant.
However, in closed loop, the plant evolves and the reference moves, so the linear term $f$ in \eqref{eq:f_affine} also drifts continuously and the network chases a moving optimum rather than settling on a fixed one.

We assume that the QP solver is fast relative to the plant; the primal rate $k_p$ sets a convergence timescale far shorter than that of the reference and closed-loop dynamics.
The different time scales allow the decoded solution to stay close to the instantaneous optimum $z^\star(x_0(t))$, tracking the optimum.
The affine structure \eqref{eq:f_affine} lets a drifting state enter only through the input to the primal population, which behaves as a slowly varying perturbation of the same kind as the ultimate-boundedness argument already analyzed.
Therefore, we can observe that the closed-loop results of Section~\ref{sec:results} converge and track the reference with small steady-state error.

A formal closed-loop guarantee is challenging because the applied input is never the exact optimum but the current anytime solution.
Therefore, standard receding-horizon arguments do not transfer directly \cite{mayne2000constrained} and must be replaced by suboptimal MPC alternatives that account for a bounded optimization error in the stability analysis.
We leave this as future work, noting that with \eqref{eq:ultimate_bound}, a boundedness of error controlled by the neuron count is a comparable argument and would take a similar form. 

\section{Results}
\label{sec:results}

We evaluate the controller on both a mass--spring--damper system and a 3-DOF hover platform from Quanser \cite{quanser_hover}.
We conduct three analyses to demonstrate the claims made in this paper, specifically, that the network tracks in closed loop, its internal states converge to the true QP optimum, and that the steady-state error shrinks with neuron count consistently with the ultimate bound of
Section~\ref{sec:stability}.

\subsection{Experiment Setup}
\label{subsec:experiment_setup}

We conduct all experiments in simulation using Nengo \cite{bekolay2014nengo}, on two plants. 
\paragraph{Spring--mass-damper.}
The first plant is a linear spring-- mass-- damper,
\begin{equation}
    \ddot p + 2\zeta\omega_n \dot p + \omega_n^2p = u
    \nonumber
\end{equation}
where $p$ is position, $u$ is scalar input force, $\omega_n = 1 \,$rad/s is the natural frequency, and $\zeta=0.2$ is the damping ratio.
With state $x = [p,\dot p]^\top$, the continuous-time model is $\dot x = Ax + Bu$, with
\begin{equation}
    A_c = \begin{bmatrix} 0 & 1 \\ -1 & -0.4 \end{bmatrix}, \qquad
    B_c = \begin{bmatrix} 0 \\ 1 \end{bmatrix}.
    \nonumber
\end{equation}
We discretize this model at $\Delta t_p = 0.1\,$s for prediction and integrate the plant at $\Delta t = 1\,$ms.
We set the state weight $Q = \operatorname{diag}(50, 1)$ and input weight $R = 0.2$, and enforce the input bound $|u| \le 1.5$ at $12$ uniformly spaced points over the horizon.
For both plants, we scale the stage weights by the prediction step, using $Q\Delta t_p$ and $R\Delta t_p$ per step.

\begin{figure}[t]
    \centering
    \includegraphics[width=\linewidth]{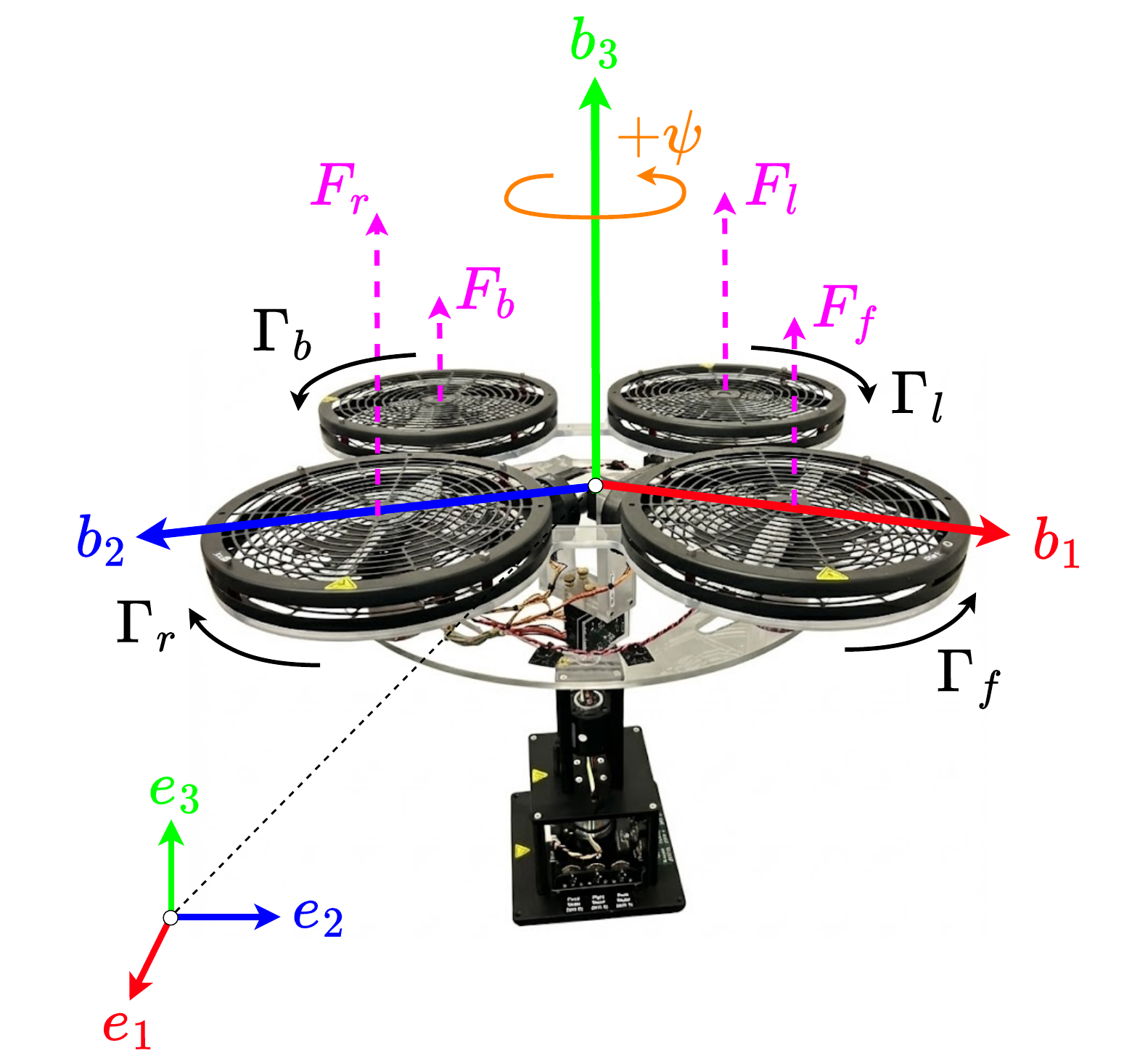}
    \caption{Quanser 3-DOF Hover, with body axes $b_1$, $b_2$, $b_3$ and rotors $f$, $b$, $l$, $r$.}
    \label{fig:hover}
\end{figure}

\paragraph{3-DOF hover.}
The second plant is the Quanser 3-DOF Hover (Fig.~\ref{fig:hover}): a four-rotor testbed mounted on a pivot at its center of mass, free to rotate in roll $\phi$, pitch $\theta$, and yaw $\psi$ about the body axes $b_1$, $b_2$, and $b_3$, respectively. 
We model it with state $x = [\phi,\theta,\psi,\dot \phi, \dot \theta, \dot \psi]^\top$ and input $u = [V_f, V_b, V_l, V_r]^\top$, where $V_f$, $V_b$, $V_l$, $V_r$ are the front, back, left, and right motor voltages. 
Differential thrust between opposing rotors drives roll and pitch; the reaction torques of the two clockwise and two counterclockwise propellers drive yaw:
\begin{align}
    J_{11}\ddot\phi   &= \ell(F_r - F_l) = \ell K_f (V_r - V_l), \nonumber\\
    J_{22}\ddot\theta &= \ell(F_f - F_b) = \ell K_f (V_f - V_b), \nonumber\\
    J_{33}\ddot\psi   &= \Gamma_l + \Gamma_r - \Gamma_f - \Gamma_b
                       = K_t (V_l + V_r) - K_t (V_f + V_b), \nonumber
\end{align}
where $J_{11}$, $J_{22}$, $J_{33}$ are the principal moments of inertia about $b_1$, $b_2$, $b_3$;
$F_i$ and $\Gamma_i$ are the thrust and reaction torque of rotor $i \in \{f,b,l,r\}$;
$\ell$ is the distance from the pivot to each rotor; $K_f$ is the thrust-force constant; and $K_t$ is the thrust-torque constant.
We use $J_{11}=J_{22}=0.0552\,$kg\,m$^2$, $J_{33}=0.110\,$kg\,m$^2$, $\ell=0.197\,$m, $K_f=0.1188\,$N/V, and $K_t=0.0036\,$N\,m/V \cite{quanser_hover}.
We set $Q=\operatorname{diag}(50,50,400,1,1,1)$ and $R=0.2\,I_4$, and enforce $|V_i|\le 3\,$V at the same $12$ horizon points.
We weight yaw eight times more than roll and pitch because its control authority, $K_t/J_{33}=0.033\,$rad\,s$^{-2}$V$^{-1}$, is $13$ times smaller than $\ell K_f/J_{11}=0.424\,$rad\,s$^{-2}$V$^{-1}$.

\paragraph{Controller and Network}
The MPC controller uses a prediction horizon of $N_p = 20$ steps ($T = N_p\Delta t_p = 2\,$s) and parameterizes the control trajectory with $N=6$ shifted Legendre coefficients.
The Nengo network represents the $Nm$ preconditioned primal (control) coefficients $w$ in one ensemble array of $Nm$ one-dimensional populations, and the $c$ dual multipliers in an array of $c$ nonnegative populations in another.
Each population has $N_\mathrm{neur}=300$ LIF neurons unless otherwise stated.
We fix the synaptic time constant at $\tau = 10\,$ms, the primal population radius at $r_w = 1$, the dual population radius at $r_\lambda = 12$, and the primal and dual flow rates at $k_p = 100\,$s$^{-1}$ and $k_d = 200\,$s$^{-1}$.

\subsection{Closed-Loop Tracking}
\label{subsec:results_tracking}
\begin{figure}[]
    \centering
    \includegraphics[width=1\linewidth]{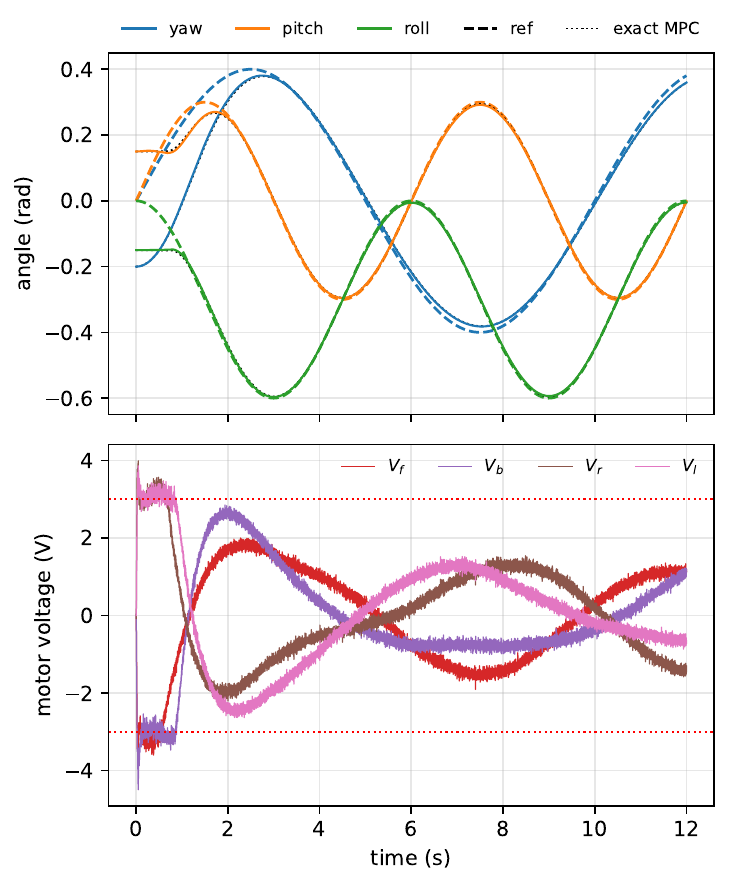}
    \caption{Closed-loop tracking of a sinusoidal reference on the 3-DOF hover system with off-reference initial conditions. Top: plant position states (solid) against the reference state (dashed) and exact MPC (dotted). Bottom: applied control inputs over time. The converged control respects the bounds $|V_i|\le 3\,$V (dotted), while the pre-convergence control briefly exceeds it. }
    \label{fig:tracking_hover}
\end{figure}

In Figure~\ref{fig:tracking_hover}, we simulate the closed-loop tracking of the 3-DOF hover system for the references $\phi_r = 0.3\cos(2\pi t/6) - 0.3$, $\theta_r = 0.3\sin(2\pi t/6)$, and $\psi_r = 0.4\sin(2\pi t/10)$\,rad,
from the off-reference initial condition $(\phi,\theta,\psi) = (-0.15, 0.15, -0.2)\,$rad at rest.
The position error enters and stays within $10\%$ of the reference amplitude after $2.3\,$s, and the normalized RMS error over $t>4\,$s is $1.5\%$, $1.5\%$, and $3.6\%$ in roll, pitch, and yaw (Table~\ref{tab:results}).
The larger yaw error is a property of the MPC design rather than of the network, as exact MPC, which solves the same QP to optimality, produces a comparable error ($3.8\%$) because yaw is weakly actuated and the input weight $R$ penalizes the required control.
Before convergence, the controller has not yet solved the QP and, as such, briefly violates the control constraints; however, the converged control respects the constraints with the multipliers active. 
We note that the violation of the control constraints is not desirable; however, it is the cost of solving the QP online as an anytime algorithm and on hardware, saturation would clip it.
By the KKT conditions \eqref{eq:kkt}, feasibility is only guaranteed at the converged optimum, and in closed loop the network chases a moving optimum without fully converging. 
Additionally, we show the plant states under ideal MPC in Fig.~\ref{fig:tracking_hover} as a reference baseline.

Table~\ref{tab:results} summarizes the results of Sections~\ref{subsec:results_tracking}--\ref{subsec:results_convergence} for both plants.

\begin{table}[]
\centering
\caption{Problem size and results for both plants. Tracking: closed loop,
$N_\mathrm{neur}=300$; settling = time after which the position error stays
within 10\% of the reference amplitude $A$; normalized RMS error
$\mathrm{RMS}/A$ over $t>4$\,s, reported per axis (Hover: roll/pitch/yaw,
$A = 0.3 / 0.3 / 0.4$\,rad; SMD: $A=1$). Exact MPC: same QP solved to
optimality (SLSQP) every 10\,ms. QP convergence: frozen QP,
$N_\mathrm{neur}=400$, first time $\|M(t)-M^\star\|/\|M^\star\|\le 10\%$.}
\label{tab:results}
\begin{tabular}{lcc}
\hline
 & SMD & 3-DOF Hover \\
\hline
State / input dim.\ $(n, m)$       & $(2, 1)$          & $(6, 4)$ \\
Decision variables $Nm$            & $6$               & $24$ \\
Constraints $c$                    & $24$              & $96$ \\
Condition number $\kappa(H)$       & $772$             & $966$ \\
Input bound                        & $|u| \le 1.5$     & $|V_i| \le 3\,$V \\
Neurons ($N_\mathrm{neur}=300$)    & $9{,}000$         & $36{,}000$ \\
\hline
Settling time                      & $1.5\,$s          & $2.3\,$s \\
RMS$/A$, network                   & $0.15\%$          & $ 1.5 / 1.5 / 3.6\%$ \\
RMS$/A$, exact MPC                 & $0.11\%$          & $1.3 / 1.3 / 3.8\%$ \\
Active constraints (frozen QP)     & $2$               & $4$ \\
QP convergence time (frozen)       & $0.10\,$s         & $0.08\,$s \\
Neuron-scaling slope               & $-1.01$           & $-1.12$ \\
\hline
\end{tabular}
\end{table}

\subsection{Convergence to the Optimum}
\label{subsec:results_convergence}

\begin{figure}[H]
    \centering
    \includegraphics[width=1\linewidth]{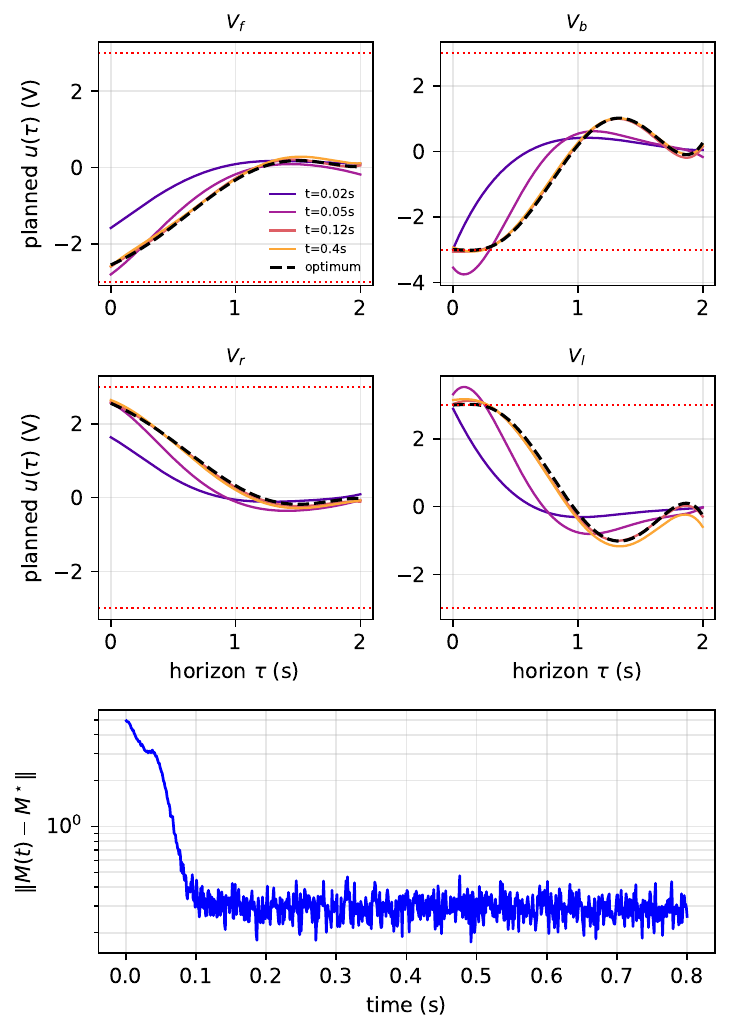}
    \caption{Convergence to the QP optimum for a frozen solution. Top: planned control trajectories $u(\tau)$ over the prediction window $N_p$ decoded from the primal network at successive intervals, converging onto the \texttt{scipy} \cite{virtanen2020scipy} optimum (dashed). Early iterations violate the constraints (dotted) and are infeasible. Bottom: coefficient error $\|M(t) - M^\star\|$, reaching the representational floor within about $0.1\,$s.}
    \label{fig:convergence_hover}
\end{figure}

To confirm that the network solves the MPC problem rather than just producing a stabilizing input, we freeze the QP for a fixed state and reference, and compare the network solution against a conventional solver (\texttt{scipy}'s SLSQP \cite{virtanen2020scipy}).
Figure~\ref{fig:convergence_hover} shows the planned control trajectory $u(\tau)$ over the prediction window $N_p$ decoded from the primal population as it evolves for the 3-DOF hover system.
Within roughly $0.1\,$s, the trajectory converges to the offline optimum, and the coefficient error $\|M(t)-M^\star\|$ levels off at the representational floor.
Table \ref{tab:results} summarizes the convergence time of the frozen QP for both systems, both of which converge by approximately $0.1\,$s.
\subsection{Ultimate Bound and Neuron Scaling}
\begin{figure}[H]
    \centering
    \includegraphics[width=1\linewidth]{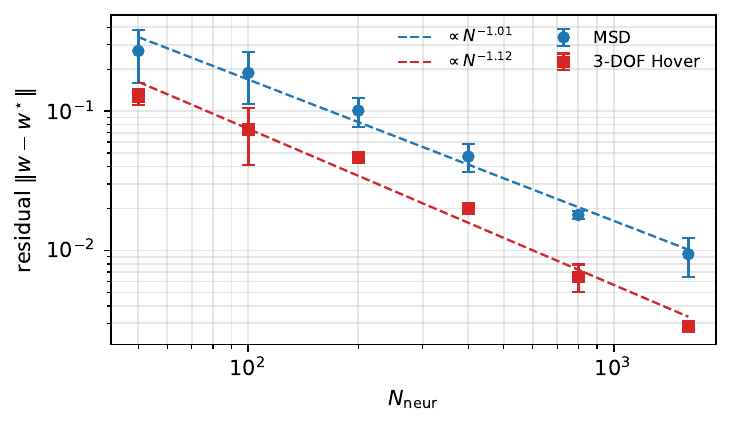}
    \caption{Steady-state error $\|w-w^\star\|$ versus neurons per ensemble over three seeds (log--log, error bars $\pm1$ s.d.). 
    The fitted trend (dashed) has a slope of $-1.01$ (SMD) and $-1.12$ (3-DOF hover), consistent with the $N_\mathrm{neur}$-dependence of the ultimate bound}
    \label{fig:sweep_combined}
\end{figure}

By \eqref{eq:ultimate_bound}, we predict that the decoded state settles within a ball of radius $\gamma \Delta(N_\mathrm{neur})$ around the optimum, which shrinks as the neuron count increases.
We measure the steady-state error $\|w-w^\star\|$ in the represented variable across $N_\mathrm{neur}\in[50,1600]$, averaged across three seeds for both systems in Figure~\ref{fig:sweep_combined}.
This is the primal component of the optimization bounded by \eqref{eq:ultimate_bound}.
The residual decreases over the full range and follows a clean trend of $\|w-w^\star\|\propto N_\mathrm{neur}^{-1.01}$ for the spring--mass--damper, and $\|w-w^\star\|\propto N_\mathrm{neur}^{-1.12}$ for the 3-DOF hover system.
This confirms the predicted trade-off that error shrinks with neuron count.
We verify the bound's dependence on $N_\mathrm{neur}$, not the constant $\gamma$, which the converse Lyapunov argument bounds only loosely.

\section{Conclusion}
\label{sec:conclusion}

We presented a fully spiking model predictive controller that solves the constrained quadratic program within the network rather than interfacing with an external solver.
A shifted Legendre representation reduces the problem to a low-order program, a primal--dual flow, realized in spiking neurons through the NEF, which solves it online.
We then provided a stability analysis of the convergence of the ideal flow, which extends to an ultimate bound that trades steady-state error against neuron count.
Both the mass--spring--damper and 3-DOF hover examples confirm the closed-loop tracking, convergence of the decoded solution to the true optimum, and the predicted error-to-neuron-count scaling.

Two limitations are left for future work. 
Specifically, the stability guarantees are open-loop, only establishing convergence of the solver state to the optimum for a fixed QP.
A formal closed-loop analysis would require the inexact and suboptimal MPC solutions of an anytime solver, as discussed in Section~\ref{sec:stability}.
Additionally, the dual population scales with the number of constraints applied, often higher than the Legendre order, as such sets the accuracy floor and is a target for improvement.

\bibliographystyle{ieeetr}
\bibliography{ref.bib}

\end{document}